\documentclass[11pt,a4paper]{article}

\usepackage[margin=0.9in]{geometry}
\usepackage[T1]{fontenc}
\usepackage{lmodern}
\usepackage{amsmath,amssymb,booktabs,graphicx,xcolor,float}
\usepackage{hyperref}

\usepackage{CJKutf8}
\newcommand{\cnname}[1]{ (\begin{CJK*}{UTF8}{gbsn}#1\end{CJK*})}

\hypersetup{
  colorlinks=true,
  linkcolor=blue!50!black,
  citecolor=blue!50!black,
  urlcolor=blue!50!black
}

\newcommand{\method}{\textsc{TreeChunk}}

\title{\textbf{\method: Memory-Efficient Prefix-Tree Training\\via Chunked Backpropagation}}

\author{
  Jiarui Zhang\cnname{张家瑞} \\
  \small\href{mailto:jiarui-z23@mails.tsinghua.edu.cn}{\texttt{jiarui-z23@mails.tsinghua.edu.cn}}
}
\date{}

\begin{document}
\maketitle

\begin{abstract}
Agentic reinforcement learning (RL) and multi-turn rollout workloads generate batches of trajectories that share long prefixes, naturally forming prefix trees.
While recent tree-attention kernels already achieve FlashAttention-level hardware utilization in both forward and backward passes, training directly on a full prefix tree still exceeds GPU memory because activations scale with the total unique tokens in the tree.
To address this memory bottleneck with small, controllable overhead, we introduce \textbf{\method}, which generalizes chunked backpropagation to prefix trees and pairs it with a memory-aware dynamic programming (DP) planner.
\method{} schedules variable-length DFS-ordered spans in reverse order, building shared ancestor KV caches once and releasing each branch's activations immediately after its gradients finish.
Across real agentic RL rollout trees and four Qwen3 model scales (0.6B to 8B) under a unified GPU memory budget, \method{} achieves \textbf{7.76$\times$--9.19$\times$} training speedup over dense sequence packing, \textbf{1.06$\times$--1.24$\times$} over \textsc{SplitTree}, and \textbf{1.12$\times$--1.35$\times$} over \textsc{AReaL-DTA (Adaptive $B$)}, while incurring only \textbf{0.7\%--1.9\%} extra prefix-forward time overhead.
\end{abstract}

\section{Introduction}
\label{sec:intro}

\begin{figure}[t]
  \centering
  \includegraphics[width=\linewidth]{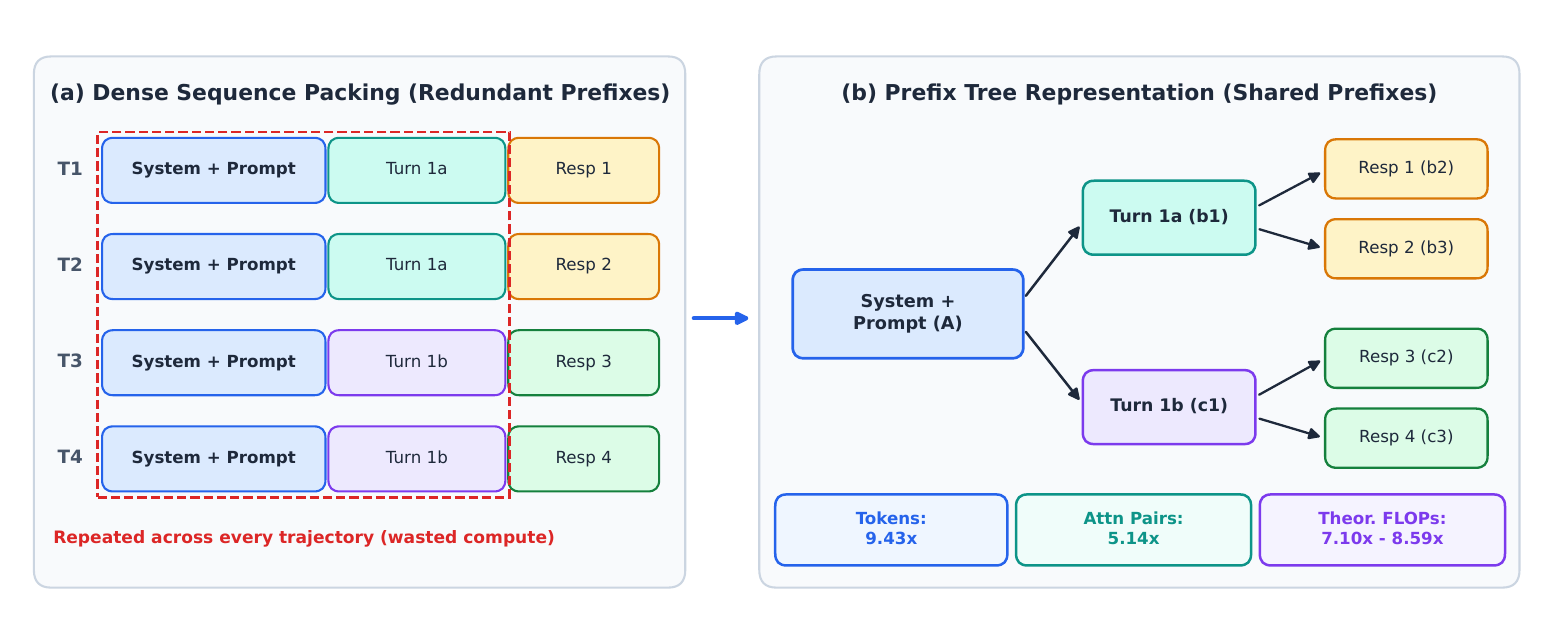}
  \caption{Prefix-tree structure in agentic RL rollouts. Merging shared prefixes yields 9.43$\times$ token compression, 5.14$\times$ attention-pair compression, and 7.10$\times$--8.59$\times$ theoretical FLOPs compression (without attention $QK$ recomputation) relative to dense sequence packing.}
  \label{fig:intro_tree}
\end{figure}

Multi-turn tool use, code generation, and agentic reinforcement learning (RL) rollouts produce groups of trajectories that share long system prompts, retrieved contexts, and intermediate reasoning prefixes~\cite{tree_training,areal_dta}.
Organizing these trajectories as a \emph{prefix tree} makes this redundancy explicit: on real agentic RL rollout trees from DynamicTreeAttn~\cite{areal_dta}, merging shared prefixes reduces unique tokens by \textbf{9.43$\times$}, causal attention pairs by \textbf{5.14$\times$}, and theoretical model FLOPs (excluding attention $QK$ recomputation) by \textbf{7.10$\times$--8.59$\times$} across 0.6B--8B models (Figure~\ref{fig:intro_tree}).

Turning this mathematical saving into end-to-end training speed is no longer primarily an operator problem: efficient tree-attention kernels already reach FlashAttention-level utilization in both forward and backward passes (e.g., Tree Training~\cite{tree_training} and MiniMax's \textsc{Tree-MSA}~\cite{tree_msa}, as well as our own tree-kernel verification in Appendix~\ref{app:kernels}).
Instead, the practical bottleneck is \textbf{GPU memory}: a single rollout tree routinely spans over a million expanded tokens (and hundreds of thousands of unique tokens), whose full-network training activations cannot fit in GPU memory without heavy recomputation or tree partitioning.

To overcome this memory wall with minimal extra compute, we build on \emph{chunked backpropagation}~\cite{chunkflow} and unlock its memory efficiency directly on prefix trees.
Specifically, \textbf{\method} partitions the tree in DFS order into variable-length spans using a memory-aware dynamic programming (DP) planner, builds shared ancestor KV caches without saving activations, and executes backpropagation in reverse DFS order so each branch's activations and KV cache are freed as soon as its gradients finish.
Existing approaches under a fixed GPU memory budget each face structural limitations:
dense sequence packing (\textsc{DensePacked}, Figure~\ref{fig:intro_tree}a) forfeits all prefix sharing;
partitioning the tree into independent subtrees (\textsc{SplitTree}) duplicates shared prefixes and still runs into activation memory limits on larger models;
and chunk-causal tree schedules such as \textsc{AReaL-DTA}~\cite{areal_dta} restrict how branching subtrees can be grouped, incurring extra prefix KV-cache rebuilds and lower hardware utilization (compared visually in Figure~\ref{fig:method}).

\paragraph{Contributions.}
\begin{enumerate}
  \item \textbf{\method}: a reverse-order chunked backpropagation schedule for prefix trees that builds shared ancestor KV caches once and releases branch activations immediately after their gradients finish.
  \item \textbf{Memory-aware DP planner}: a fast dynamic programming planner over DFS-ordered spans that minimizes total training time under a GPU memory budget.
\end{enumerate}

\section{Method: \method}
\label{sec:method}

We keep the main text focused on visual intuition; complete pseudocode and DP formulations are provided in Appendix~\ref{app:algo}.

\subsection{Reverse-Order Chunked Backpropagation on Prefix Trees}
\label{sec:method_chunk}

\begin{figure}[t]
  \centering
  \includegraphics[width=\linewidth]{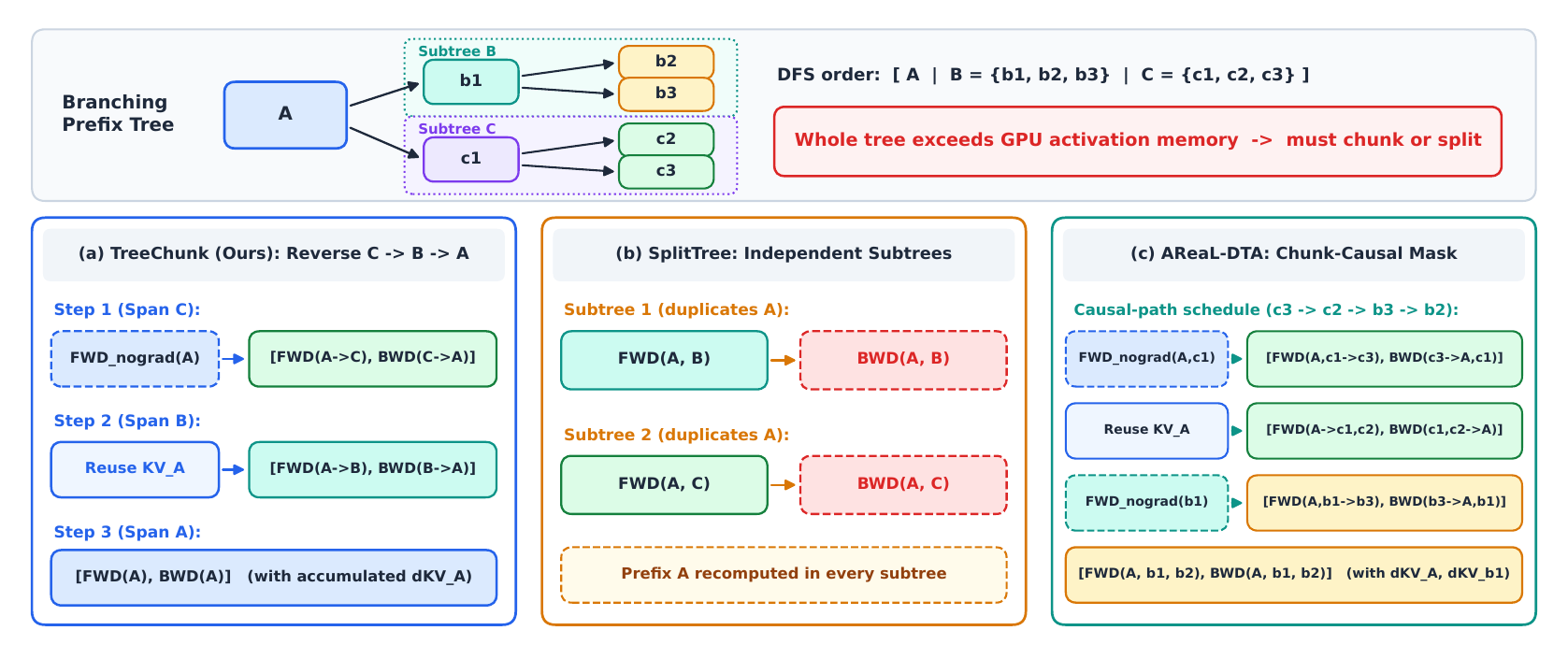}
  \caption{Visual comparison of \method{}, \textsc{SplitTree}, and \textsc{AReaL-DTA} on a branching prefix tree ($B = \{b_1, b_2, b_3\}$, $C = \{c_1, c_2, c_3\}$).}
  \label{fig:method}
\end{figure}

Consider a branching prefix tree with root segment $A$ and two branching subtrees $B = \{b_1, b_2, b_3\}$ ($b_1 \to b_2, b_3$) and $C = \{c_1, c_2, c_3\}$ ($c_1 \to c_2, c_3$), shown in Figure~\ref{fig:method}.
\method{} processes spans in \textbf{reverse DFS order} ($C \to B \to A$): it builds the ancestor KV cache $\mathrm{KV}_A$ once via a no-grad forward pass (\texttt{FWD\_nograd}, abbreviated \texttt{FWD\_ng} in Table~\ref{tab:train} and \texttt{F1} in Algorithm~1), runs forward and backward on subtree $C$ and then subtree $B$ while reusing $\mathrm{KV}_A$ and immediately freeing each span's activations, and finally completes $A$ using the accumulated upstream KV gradient $\nabla\mathrm{KV}_A$.
In contrast, \textsc{SplitTree} duplicates and recomputes $A$ across independent subtrees, while \textsc{AReaL-DTA}'s chunk-causal mask cannot merge sibling segments ($b_2, b_3$ or $c_2, c_3$) within a single block, forcing finer splits and extra \texttt{FWD\_nograd} rebuilds.

\paragraph{Peak memory bound.}
Let $|T|$ denote the total unique tokens in the tree and $D_{\max}$ its longest root-to-leaf path.
Whereas whole-tree training requires $M_{\text{whole}} = M_{\text{model}} + c_{\text{act}}\,|T|$ memory, processing any span $S$ with ancestor prefix $P(S)$ ($|P(S)| \le D_{\max}$) in \method{} bounds peak GPU memory by
\begin{equation}
  M_{\text{peak}}(S)
  \;\le\; M_{\text{model}}
  \;+\; \underbrace{c_{\text{kv}}\,D_{\max}}_{\text{longest-path KV cache \& }\nabla\text{KV}}
  \;+\; \underbrace{c_{\text{act}}\,|S|}_{\text{chunk full activations}},
  \label{eq:mem_bound}
\end{equation}
where $c_{\text{kv}} = O(L\,H_{\text{kv}}\,d\,b)$ bytes per cached token (storing $K,V$, upstream $\nabla K, \nabla V$, and the active prefix view across $L$ layers with $H_{\text{kv}}$ KV heads of dimension $d$ in $b$-byte precision) and $c_{\text{act}}$ is the full per-token activation footprint.
Because $c_{\text{kv}} \ll c_{\text{act}}$ (especially under GQA) and $D_{\max} \ll |T|$ on branching trees, \method{} decouples activation memory from total tree size $|T|$ without resorting to activation recomputation.

\subsection{Memory-Aware DP Planner}
\label{sec:method_planner}

On real rollout trees, span boundaries govern a direct tradeoff between peak activation memory (larger $|S|$ increases $c_{\text{act}}|S|$) and prefix KV-cache rebuild work (smaller spans trigger more prefix forwards).
Given a memory budget $M_{\text{budget}}$ and an offline-fitted cost model, \method{} finds a DFS-ordered span partition $\mathcal{P} = \{S_1, \dots, S_m\}$ (executed in reverse order $i = m, \dots, 1$) via dynamic programming:
\begin{equation}
  \min_{\mathcal{P}} \sum_{i=1}^{m} \Big(\, T_{\text{prefix}}\big(\Delta P_i\big) + T_{\text{chunk}}\big(S_i,\, P(S_i)\big) \,\Big)
  \quad\text{s.t.}\quad
  \max_{1 \le i \le m} M_{\text{peak}}(S_i) \le M_{\text{budget}},
  \label{eq:dp_obj}
\end{equation}
where $\Delta P_i = P(S_i) \setminus P(S_{i+1})$ (with $P(S_{m+1}) = \emptyset$) denotes the ancestor prefix tokens not already resident in the KV cache from the previous span.
Because KV-cache chunking is strictly cheaper than activation recomputation under realistic budgets, \method{} avoids checkpointing altogether across all four model scales while keeping total CPU planning time below 0.1\% of training wall time.
The underlying tree attention kernel matches FlashAttention HFU (Appendix~\ref{app:kernels}), ensuring that measured speedups reflect memory and scheduling gains rather than kernel discrepancies.

\section{Experiments}
\label{sec:exp}

\subsection{Experimental Setup}
\label{sec:exp_setup}

We evaluate on real agentic RL rollout trees from DynamicTreeAttn~\cite{areal_dta} across four Qwen3 decoder scales (\textbf{0.6B}, \textbf{1.7B}, \textbf{4B}, and \textbf{8B}) on a single NVIDIA RTX PRO 5000 GPU.
For training, all four method families (\textsc{DensePacked}, \textsc{SplitTree}, \textsc{AReaL-DTA (Adaptive $B$)}, and \method{}) operate under a \textbf{unified GPU memory budget} with per-tree adaptive planning and activation checkpointing enabled whenever needed (dataset size, precision, exact memory budget, selective checkpointing details, and FP32 gradient equivalence checks are provided in Appendix~\ref{app:protocol}).

\subsection{Main Results}
\label{sec:exp_main}

\begin{figure}[H]
  \centering
  \includegraphics[width=0.90\linewidth]{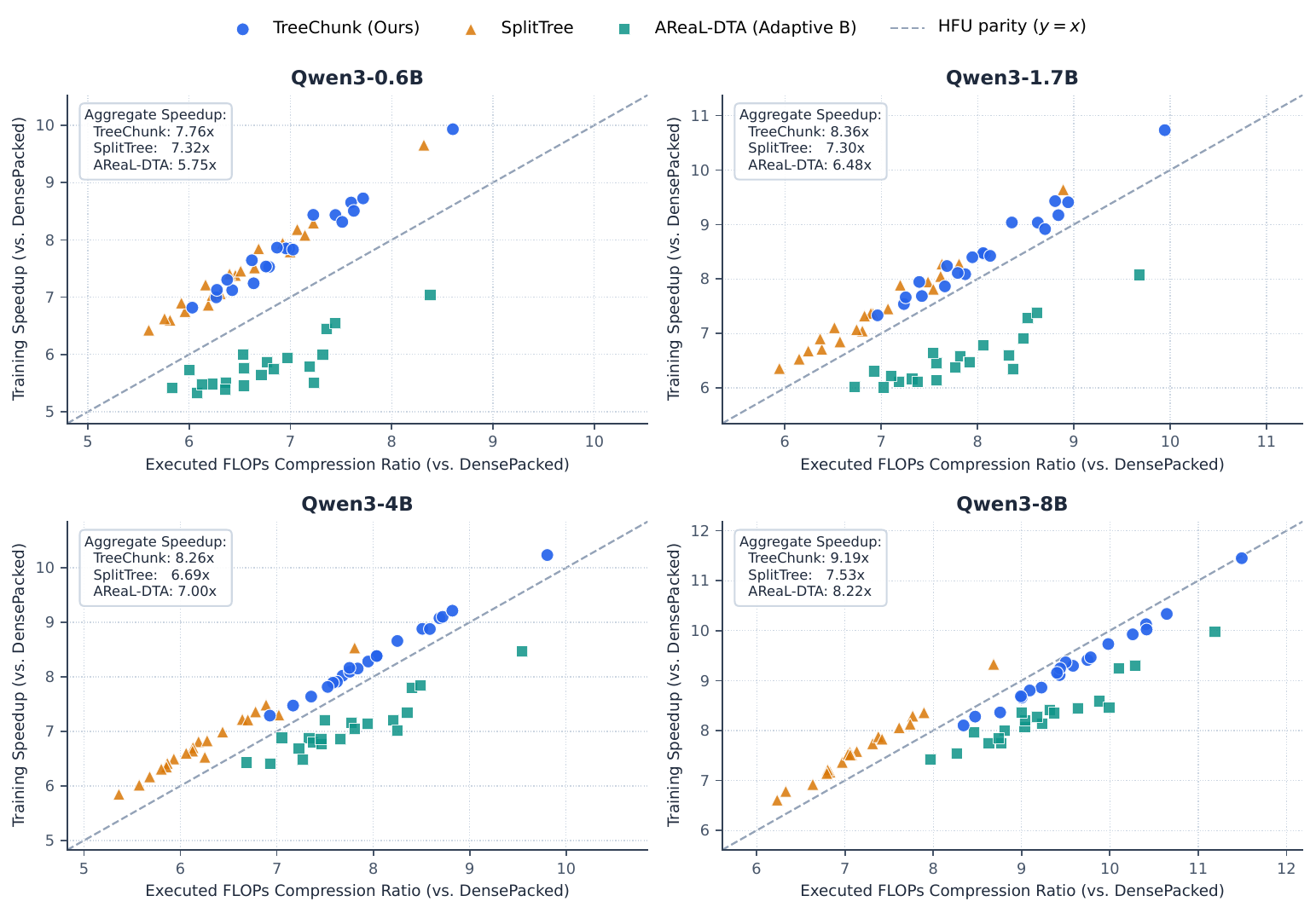}
  \caption{Per-tree training speedup over \textsc{DensePacked} versus executed FLOPs compression ratio across the rollout benchmark. Dashed lines denote HFU parity ($y=x$) with \textsc{DensePacked}.}
  \label{fig:scatter}
\end{figure}

Table~\ref{tab:train} and Figure~\ref{fig:scatter} compare all four methods under the unified memory budget (forward-only inference results are in Appendix~\ref{app:infer}).
Writing $\text{Speedup} = \text{FLOPs Comp.} \times (\text{HFU}/\text{HFU}_{\text{dense}})$ isolates why \method{} wins at every scale:
\begin{itemize}\setlength{\itemsep}{2pt}
  \item \textbf{vs.\ \textsc{SplitTree} (1.06$\times$--1.24$\times$ faster):} \textsc{SplitTree} sustains high HFU, but prefix duplication and forced checkpointing on larger models erode its FLOPs compression.
  \item \textbf{vs.\ \textsc{AReaL-DTA (Adaptive $B$)} (1.12$\times$--1.35$\times$ faster):} \textsc{AReaL-DTA}'s chunk-causal mask limits GPU utilization (HFU) and incurs 2.4$\times$--5.3$\times$ higher \texttt{FWD\_ng} prefix-rebuild overhead than \method{}'s 0.7\%--1.9\%.
  \item \textbf{vs.\ \textsc{DensePacked} (7.76$\times$--9.19$\times$ faster):} \method{} converts prefix sharing directly into wall-clock speedup; at 8B, its executed FLOPs compression ($9.47\times$) even surpasses the no-checkpointing theoretical ratio ($8.59\times$) because \textsc{DensePacked} must checkpoint 46.2\% of layers while \method{} stays at 0\%.
\end{itemize}
Across all scales, \method{}'s DP planner adds $<0.1\%$ CPU overhead (0.04--0.22\,s total).

\begin{table}[H]
  \centering
  \small
  \caption{Unified training comparison under the same GPU memory budget (all baselines strengthened with adaptive planning; details in Appendix~\ref{app:protocol}). ``Wall'', ``FLOPs'', and ``Plan'' are benchmark totals, with speedup and FLOPs compression ratio vs.\ \textsc{DensePacked} in parentheses; ``\texttt{FWD\_ng}'' reports the share of wall time (and executed FLOPs in parentheses) spent on no-grad prefix KV builds (\texttt{FWD\_nograd}); ``Peak'' is max peak allocated GPU memory.}
  \label{tab:train}
  \setlength{\tabcolsep}{4pt}
  \resizebox{\linewidth}{!}{%
  \begin{tabular}{llrrrrrr}
    \toprule
    \textbf{Model} & \textbf{Method} & \textbf{Wall (s)} & \textbf{FLOPs (P)} & \textbf{\texttt{FWD\_ng}} & \textbf{HFU} & \textbf{Plan (s)} & \textbf{Peak} \\
    \midrule
    0.6B & \textsc{DensePacked}           & 2055.4 (1.00$\times$) &  201.6 (1.00$\times$) & ---           & 38.0\% &  0.03 & 42.8\,G \\
         & \textsc{SplitTree}             &  280.8 (7.32$\times$) &   31.5 (6.40$\times$) & ---           & 43.5\% &  1.58 & 60.5\,G \\
         & \textsc{AReaL-DTA (Adaptive $B$)} &  357.4 (5.75$\times$) &   30.4 (6.63$\times$) & 3.7\% (4.3\%) & 33.0\% & 10.25 & 18.4\,G \\
         & \textbf{\method}               & \textbf{264.9 (7.76$\times$)} & \textbf{29.3 (6.88$\times$)} & \textbf{0.7\% (0.8\%)} & \textbf{42.9\%} & \textbf{0.22} & 68.5\,G \\
    \midrule
    1.7B & \textsc{DensePacked}           & 3572.3 (1.00$\times$) &  417.6 (1.00$\times$) & ---           & 45.3\% &  0.03 & 54.8\,G \\
         & \textsc{SplitTree}             &  489.2 (7.30$\times$) &   60.9 (6.86$\times$) & ---           & 48.2\% &  1.60 & 61.4\,G \\
         & \textsc{AReaL-DTA (Adaptive $B$)} &  551.1 (6.48$\times$) &   54.4 (7.68$\times$) & 3.6\% (4.4\%) & 38.3\% & 10.23 & 28.9\,G \\
         & \textbf{\method}               & \textbf{427.1 (8.36$\times$)} & \textbf{52.4 (7.96$\times$)} & \textbf{0.7\% (0.8\%)} & \textbf{47.6\%} & \textbf{0.14} & 66.8\,G \\
    \midrule
    4B   & \textsc{DensePacked}           & 7838.3 (1.00$\times$) & 1004.9 (1.00$\times$) & ---           & 49.7\% &  0.03 & 62.1\,G \\
         & \textsc{SplitTree}             & 1171.7 (6.69$\times$) &  162.8 (6.17$\times$) & ---           & 53.9\% &  1.62 & 61.0\,G \\
         & \textsc{AReaL-DTA (Adaptive $B$)} & 1119.7 (7.00$\times$) &  131.7 (7.63$\times$) & 4.0\% (4.7\%) & 45.6\% & 10.18 & 54.9\,G \\
         & \textbf{\method}               & \textbf{948.5 (8.26$\times$)} & \textbf{126.9 (7.92$\times$)} & \textbf{1.1\% (1.1\%)} & \textbf{51.9\%} & \textbf{0.06} & 63.7\,G \\
    \midrule
    8B   & \textsc{DensePacked}           & 13910.7 (1.00$\times$) & 1916.1 (1.00$\times$) & ---           & 53.4\% &  0.03 & 62.4\,G \\
         & \textsc{SplitTree}             &  1847.8 (7.53$\times$) &  269.9 (7.10$\times$) & ---           & 56.6\% &  1.49 & 61.4\,G \\
         & \textsc{AReaL-DTA (Adaptive $B$)} &  1692.3 (8.22$\times$) &  210.1 (9.12$\times$) & 4.6\% (5.9\%) & 48.1\% & 10.18 & 63.1\,G \\
         & \textbf{\method}               & \textbf{1514.0 (9.19$\times$)} & \textbf{202.3 (9.47$\times$)} & \textbf{1.9\% (2.2\%)} & \textbf{51.8\%} & \textbf{0.04} & 62.4\,G \\
    \bottomrule
  \end{tabular}}
\end{table}

\subsection{Ablation Study: DP Planner and Cost-Model Accuracy}
\label{sec:exp_ablation}

Table~\ref{tab:ablation} isolates \method{}'s DP planner against the largest feasible power-of-two fixed block size per model on identical kernels (zero OOMs).
Variable-length DP planning cuts training wall time by \textbf{3.7\%--7.9\%}, with larger gains on larger models (4B--8B) where memory pressure is highest.

\begin{table}[H]
  \centering
  \small
  \caption{DP planner ablation for \method{} (aggregate training wall time in seconds, identical kernels, zero OOMs). Fixed-$B$ lists the largest feasible power-of-two $B$ per model in parentheses.}
  \label{tab:ablation}
  \resizebox{\linewidth}{!}{%
  \begin{tabular}{lrrrr}
    \toprule
    \textbf{Configuration} & \textbf{0.6B} & \textbf{1.7B} & \textbf{4B} & \textbf{8B} \\
    \midrule
    \method{} (w/o DP Planner)         & 275.0 ($B{=}32\text{k}$) & 451.7 ($B{=}16\text{k}$) & 1017.7 ($B{=}8\text{k}$)  & 1643.1 ($B{=}4\text{k}$) \\
    \textbf{\method{} (w/ DP Planner)} & \textbf{264.9 ($-3.7\%$)} & \textbf{427.1 ($-5.4\%$)} & \textbf{948.5 ($-6.8\%$)} & \textbf{1514.0 ($-7.9\%$)} \\
    \bottomrule
  \end{tabular}}
\end{table}

\paragraph{Cost-model profiling and prediction accuracy.}
\method{}'s DP planner relies on two lightweight offline-fitted models calibrated once per architecture via short synthetic block sweeps, parameterized by chunk size $B = |S|$, cached prefix length $P = |P(S)|$, and visible attention pairs $E$ in the chunk:
(1) a non-negative least-squares (NNLS) \emph{latency model} $T(B, P, E) = c_0 + c_{\text{tok}} B + c_{\text{pref}} P + c_{\text{pair}} E$ fit separately for chunk forward/backward and no-grad prefix builds; and
(2) a linear \emph{peak-memory model} $M_{\text{peak}}(B, P, D_{\max}) = m_{\text{static}} + m_{\text{tok}} B + m_{\text{pref}} P + m_{\text{cache}} D_{\max}$ mirroring Eq.~\eqref{eq:mem_bound}.
Table~\ref{tab:cost_acc} validates both models on the real rollout benchmark: prediction error drops to \textbf{1.1\%--1.5\%} for wall time at 1.7B--8B and \textbf{0.8\%--1.3\%} for peak allocated memory at 4B--8B, with zero OOMs across all scales.

\begin{table}[H]
  \centering
  \small
  \caption{Offline cost-model prediction accuracy on real rollout trees (\method{}). MAPE is mean absolute percentage error across trees; ``Agg.\ Time Err.'' is relative error on benchmark total wall time.}
  \label{tab:cost_acc}
  \begin{tabular}{lrrrr}
    \toprule
    \textbf{Model} & \textbf{Time MAPE} & \textbf{Agg.\ Time Err.} & \textbf{Peak Mem.\ MAPE} & \textbf{OOMs} \\
    \midrule
    0.6B & 5.9\% & $-5.9\%$ & 8.9\% & 0 \\
    1.7B & 1.1\% & $-1.0\%$ & 4.3\% & 0 \\
    4B   & 1.5\% & $-1.5\%$ & 1.3\% & 0 \\
    8B   & 1.5\% & $-1.5\%$ & 0.8\% & 0 \\
    \bottomrule
  \end{tabular}
\end{table}

\section{Related Work}
\label{sec:related}

\paragraph{Prefix-Tree Inference and Training.}
Shared-prefix execution is well established for LLM inference, including RadixAttention~\cite{sglang} and Hydragen~\cite{hydragen}.
For training on rollout trees, Tree Training~\cite{tree_training} formalizes DFS tree serialization and redundancy-free partitioning, \textsc{AReaL-DTA}~\cite{areal_dta} introduces dynamic tree attention with chunk-causal masks and trie-ordered scheduling, and \textsc{Tree-MSA}~\cite{tree_msa} integrates block-aligned prefix-tree packing with sparse attention for production-scale agent RL.
\method{} complements these systems by directly addressing the single-GPU activation memory wall through reverse-order chunked backpropagation and DP span planning.
Moreover, \method{} is orthogonal to layerwise activation checkpointing and distributed parallelism such as context parallelism~\cite{tree_msa}, making it directly composable with multi-GPU training at larger scales.

\paragraph{Memory-Efficient Long-Context Training.}
Activation checkpointing~\cite{chen2016ckpt} and selective activation recomputation~\cite{korthikanti2023selective} trade extra forward compute for lower activation memory.
ChunkFlow~\cite{chunkflow} introduces chunked backpropagation for long linear sequences.
\method{} extends chunked backpropagation to branching prefix trees, reusing ancestor KV caches across sibling branches and optimizing span boundaries via dynamic programming.

\section{Conclusion}
\label{sec:conclusion}

We presented \method{}, a memory-efficient prefix-tree training framework built around reverse-order chunked backpropagation and a fast memory-aware DP planner.
Under a fair unified evaluation across four Qwen3 model scales, \method{} consistently outperforms dense packing, tree splitting, and \textsc{AReaL-DTA (Adaptive $B$)}.

\section*{Acknowledgements}
This project is an undergraduate research project advised by Prof.\ Yang Yuan.

\bibliographystyle{plain}
\bibliography{references}

\clearpage
\appendix

\section{Kernel Efficiency Verification}
\label{app:kernels}

Our experiments assume that tree attention itself is not the throughput bottleneck.
To verify this premise, Table~\ref{tab:kernel_hfu} reports 20-tree kernel-level HFU on RTX PRO 5000 (258\,TFLOPS BF16 peak) comparing our FlashAttention-2-style~\cite{flashattention2} whole-tree (\texttt{tree\_cuda}) and zero-copy split-KV (\texttt{tree\_block}) kernels against \texttt{flash\_attn\_varlen\_func}.
Both kernels match FlashAttention HFU in forward and backward passes while reducing peak allocation on \texttt{call10.pt} ($H=32$) by 5.24\,GiB.

\begin{table}[h]
  \centering
  \small
  \caption{20-tree kernel-level HFU (\%) vs.\ \texttt{flash\_attn\_varlen\_func} ($D=128$, BF16, RTX PRO 5000).}
  \label{tab:kernel_hfu}
  \resizebox{\linewidth}{!}{%
  \begin{tabular}{lcccc}
    \toprule
    \textbf{Kernel} & \textbf{Fwd HFU ($H=16$)} & \textbf{Bwd HFU ($H=16$)} & \textbf{Fwd HFU ($H=32$)} & \textbf{Bwd HFU ($H=32$)} \\
    \midrule
    \texttt{flash\_attn\_varlen} & 80.5\% & 69.5\% & 80.8\% & 70.4\% \\
    \texttt{tree\_cuda} (whole)  & 81.1\% & 65.5\% & 81.9\% & 65.9\% \\
    \texttt{tree\_block} (16k, split-KV) & 79.5\% & 66.7\% & 81.7\% & 67.2\% \\
    \texttt{tree\_block} (4k, split-KV)  & 75.8\% & 63.9\% & 76.9\% & 64.7\% \\
    \bottomrule
  \end{tabular}}
\end{table}

\section{Algorithms and Pseudocode}
\label{app:algo}

Algorithm~1 summarizes the reverse-order chunked backpropagation loop executed by \method{} for any DP-selected DFS span partition.

\begin{figure}[h]
\centering
\begin{minipage}{0.95\linewidth}
\hrule\vspace{4pt}
\noindent\textbf{Algorithm 1:} \method{}: Reverse-Order Chunked Backpropagation on Prefix Trees
\vspace{4pt}\hrule\vspace{4pt}
\small
\noindent\textbf{Require:} Prefix tree $T$ in DFS order, DP span partition $\{S_1, \dots, S_m\}$, selective-ckpt layers $k$.
\begin{enumerate}\setlength{\itemsep}{2pt}
  \item Initialize empty ancestor KV cache $\mathcal{K}, \mathcal{V}$ and downstream KV-gradient buffer $\nabla\mathcal{K}, \nabla\mathcal{V}$.
  \item \textbf{for} $i = m$ \textbf{downto} $1$ \textbf{do}
  \item \quad $P_i \gets \mathrm{Ancestors}(S_i)$ \hfill \textit{// unique prefix path outside $S_i$}
  \item \quad Build missing KV entries in $P_i \setminus \mathcal{K}$ via no-grad forward (\texttt{FWD\_nograd} / \texttt{F1}).
  \item \quad Run forward+backward (\texttt{F2}) on $S_i$ attending to $(\mathcal{K}[P_i], \mathcal{V}[P_i])$ via split-KV \texttt{tree\_block}.
  \item \quad Accumulate parameter gradients $\nabla\theta$ and add $\nabla\mathrm{KV}_{P_i}$ into $(\nabla\mathcal{K}[P_i], \nabla\mathcal{V}[P_i])$.
  \item \quad Discard activations of $S_i$ and evict KV entries not needed by $P_{i-1}$.
  \item \textbf{end for}
\end{enumerate}
\vspace{2pt}\hrule
\end{minipage}
\label{alg:treechunk}
\end{figure}

\paragraph{DP planner recurrence.}
Let $0 = c_0 < c_1 < \dots < c_M = |T|$ denote the ordered candidate DFS cut points of the prefix tree.
For any candidate span $S = [c_i, c_j)$ ($i < j$) of length $B_{i,j} = c_j - c_i$, let $P(c_i)$ be the external ancestor prefix length at $c_i$, $E(c_i, c_j)$ be the visible causal attention pairs within $S$, and $\Delta P(c_i, c_j)$ be the frontier ancestor tokens inside $S$ needed by the right boundary $c_j$ (with external prefix length $P_{\text{ext}}(c_i, c_j)$ before $c_i$, and $\Delta P(c_i, c_j) = \emptyset$ when $c_j = |T|$).
For a given selective-checkpointing layer count $k \in [0, L]$, let $\mathrm{DP}_k[j]$ be the minimum predicted wall time to cover $[0, c_j)$ under the planner memory budget $M_{\text{budget}}$:
\begin{equation}
  \begin{aligned}
    \mathrm{DP}_k[0] &= 0, \\
    \mathrm{DP}_k[j] &= \min_{\substack{0 \le i < j \\ M_{\text{peak}}^{(k)}(B_{i,j},\, P(c_i),\, D_{\max}) \le M_{\text{budget}}}}
    \Big(\, \mathrm{DP}_k[i] + T_{\text{chunk}}^{(k)}\big(B_{i,j},\, P(c_i),\, E(c_i, c_j)\big) \\
    &\hspace{13em} + T_{\text{prefix}}\big(\Delta P(c_i, c_j),\, P_{\text{ext}}(c_i, c_j)\big) \,\Big),
  \end{aligned}
  \label{eq:dp_rec}
\end{equation}
where $T_{\text{prefix}} = 0$ whenever $\Delta P(c_i, c_j) = \emptyset$.
The planner evaluates candidate $k \in [0, L]$ and selects the pair $(k, \mathcal{P})$ minimizing $\mathrm{DP}_k[M]$, reconstructing $\mathcal{P}$ via standard backpointers.

\section{Unified Fair Evaluation Protocol}
\label{app:protocol}

\paragraph{Dataset, hardware, models, and memory budget.}
The evaluation benchmark consists of 20 complete agentic RL rollout trees from DynamicTreeAttn~\cite{areal_dta} (4,901 sequences; 3.40M unique tokens vs.\ 32.0M expanded tokens, with every tree spanning 1.00M--1.95M expanded tokens and 85k--227k unique tokens).
All experiments run on NVIDIA RTX PRO 5000 (72\,GiB, Blackwell \texttt{sm\_120}) in BF16 across four Qwen3 decoder architectures: 0.6B (28L), 1.7B (28L), 4B (36L), and 8B (36L, untied input/output embeddings).
For training, we set the unified planner memory budget to \textbf{66\,GiB} across all four method families---leaving 6\,GiB of headroom on the 72\,GiB device for CUDA context overhead and PyTorch caching-allocator fragmentation (with \texttt{expandable\_segments:True})---resulting in zero OOMs across all completed 20-tree runs.
Note that 66\,GiB is the planner's predicted memory target; the slight measured peak-memory overruns for \method{} at 0.6B (68.5\,GiB) and 1.7B (66.8\,GiB) in Table~\ref{tab:train} reflect the linear peak-memory model's prediction error (Table~\ref{tab:cost_acc}), while still remaining safely within the 72\,GiB device limit with zero OOMs.

\paragraph{Unified selective checkpointing and adaptive planners.}
To eliminate unfair advantages from checkpointing or fixed hyperparameters, all four method families share the same selective layer checkpointing engine ($k \in [0, L]$ checkpointed decoder layers):
\begin{itemize}
  \item \textbf{\textsc{SplitTree}}: Exact $O(S^2)$ DP over DFS sequence spans; each span independently selects the minimum feasible $k^* \in [0, L]$ via closed-form memory inversion.
  \item \textbf{\textsc{AReaL-DTA (Adaptive $B$)}}: Per-tree search over $B \in \{1024, 2048, 4096, 8192, 16384, -1\}$ and minimum feasible $k^*(B)$, selecting the lowest predicted wall time.
  \item \textbf{\method{}}: Joint DP search over DFS span partitions and $k \in [0, L]$.
  \item \textbf{\textsc{DensePacked}}: Per-tree search over packing capacity and minimum feasible $k^*$.
\end{itemize}
All four methods (including mixed per-span selective checkpointing) were verified against an independent FP32 reference on CPU (max loss error $\le 3.8\times 10^{-6}$, max gradient error $\le 3.3\times 10^{-6}$) and via BF16 GPU regression tests.

\section{Forward-Only Inference}
\label{app:infer}

Because forward-only logprob scoring stores no training activations, entire rollout trees fit directly in GPU memory as \textsc{WholeTree} without chunked backpropagation.
Table~\ref{tab:infer} compares \textsc{WholeTree} against \textsc{AReaL-DTA} and \textsc{DensePacked} across the 20 rollout trees.
Both \textsc{AReaL-DTA} and \textsc{WholeTree} achieve the full $7.10\times$--$8.59\times$ FLOPs compression over \textsc{DensePacked}, but \textsc{AReaL-DTA}'s chunk-causal partitioning lowers HFU to 29.9\%--53.8\%, whereas \textsc{WholeTree} matches or exceeds \textsc{DensePacked}'s HFU (43.6\%--63.4\%) and converts the full FLOPs compression directly into $7.47\times$--$8.85\times$ wall-clock speedup across 0.6B--8B.

\begin{table}[h]
  \centering
  \small
  \caption{Forward-only inference across the 20 rollout trees. Parentheses report speedup (``Wall'') and executed FLOPs compression ratio (``FLOPs'') relative to \textsc{DensePacked}.}
  \label{tab:infer}
  \begin{tabular}{llrrr}
    \toprule
    \textbf{Model} & \textbf{Method} & \textbf{Wall (s)} & \textbf{FLOPs (P)} & \textbf{HFU} \\
    \midrule
    0.6B & \textsc{DensePacked} &  590.7 (1.00$\times$) &  63.0 (1.00$\times$) & 41.4\% \\
         & \textsc{AReaL-DTA}   &  115.3 (5.12$\times$) &   8.9 (7.10$\times$) & 29.9\% \\
         & \textbf{\textsc{WholeTree}} & \textbf{79.1 (7.47$\times$)} & \textbf{8.9 (7.10$\times$)} & \textbf{43.6\%} \\
    \midrule
    1.7B & \textsc{DensePacked} &  967.5 (1.00$\times$) & 135.0 (1.00$\times$) & 54.1\% \\
         & \textsc{AReaL-DTA}   &  172.1 (5.62$\times$) &  16.5 (8.17$\times$) & 37.2\% \\
         & \textbf{\textsc{WholeTree}} & \textbf{123.3 (7.85$\times$)} & \textbf{16.5 (8.17$\times$)} & \textbf{52.0\%} \\
    \midrule
    4B   & \textsc{DensePacked} & 2124.9 (1.00$\times$) & 321.5 (1.00$\times$) & 58.7\% \\
         & \textsc{AReaL-DTA}   &  327.5 (6.49$\times$) &  39.8 (8.09$\times$) & 47.1\% \\
         & \textbf{\textsc{WholeTree}} & \textbf{262.2 (8.10$\times$)} & \textbf{39.8 (8.09$\times$)} & \textbf{58.8\%} \\
    \midrule
    8B   & \textsc{DensePacked} & 3454.2 (1.00$\times$) & 548.6 (1.00$\times$) & 61.6\% \\
         & \textsc{AReaL-DTA}   &  460.4 (7.50$\times$) &  63.8 (8.59$\times$) & 53.8\% \\
         & \textbf{\textsc{WholeTree}} & \textbf{390.4 (8.85$\times$)} & \textbf{63.8 (8.59$\times$)} & \textbf{63.4\%} \\
    \bottomrule
  \end{tabular}
\end{table}

\end{document}